\documentclass[sigconf]{acmart}

\copyrightyear{2027}
\acmYear{2027}
\setcopyright{cc}
\setcctype{by}
\acmConference[KDD 2027]{Proceedings of the 33rd ACM SIGKDD Conference on Knowledge Discovery and Data Mining V.1}{August 1--5, 2027}{San Jose, CA, USA.}
\acmBooktitle{Proceedings of the 33rd ACM SIGKDD Conference on Knowledge Discovery and Data Mining V.1 (KDD 2027), August 1--5, 2027, San Jose, CA, USA}
\acmISBN{979-8-4007-3134-1/2027/08}
\acmDOI{10.1145/3862868.3871579}
\AtBeginDocument{}

\usepackage{booktabs}
\usepackage{array}
\usepackage{colortbl}
\usepackage{multirow}
\usepackage{placeins}

\usepackage{pgfplots}
\pgfplotsset{compat=1.18}
\usepgfplotslibrary{groupplots}
\usepgfplotslibrary{fillbetween}
\usetikzlibrary{arrows.meta,backgrounds,calc,decorations.pathreplacing,fit,patterns,positioning,shapes.geometric}
\pgfplotsset{seederr/.style={error bars/.cd, y dir=both, y explicit,
  error bar style={black!55, line width=0.3pt}, error mark options={black!55, line width=0.3pt, mark size=1pt}}}

\definecolor{cSlate}{HTML}{35566E}
\definecolor{cSteel}{HTML}{7BA0BE}
\definecolor{cOrange}{HTML}{D89A54}
\definecolor{cGrey}{HTML}{ACA79C}
\definecolor{cSage}{HTML}{6E8E6A}
\definecolor{cRust}{HTML}{B26A5E}
\definecolor{cTeal}{HTML}{4C8C8C}
\definecolor{cSand}{HTML}{E9D7B5}
\definecolor{cMist}{HTML}{EAF0F2}

\newcommand{\researchanswer}[2]{\par\addvspace{\smallskipamount}\noindent
  \begingroup\setlength{\fboxsep}{5pt}\colorbox{cSage!14}{\parbox{\dimexpr\columnwidth-2\fboxsep\relax}{\textbf{RQ#1 Answer.} #2}}\endgroup\par\addvspace{\smallskipamount}}

\tikzset{
  arva arrow/.style={-{Stealth[length=2.1mm,width=1.5mm]}, draw=cSlate, line width=0.8pt},
  arva dashed/.style={-{Stealth[length=1.8mm,width=1.3mm]}, draw=cSteel, line width=0.65pt, dashed},
  arva step/.style={circle, fill=cSlate, text=white, font=\bfseries\footnotesize, inner sep=1.7pt},
  arva orbit/.style={draw=cSteel!65, line width=0.55pt},
  arva label/.style={font=\footnotesize, text=cSlate, align=center},
  arva note/.style={font=\footnotesize, text=black!70, align=center}
}

\pgfplotsset{
  mutedaxis/.style={
    width=\columnwidth, height=4.3cm,
    axis line style={draw=black!55, line width=0.4pt},
    tick style={draw=black!55, line width=0.4pt},
    tick align=outside,
    tick label style={font=\footnotesize},
    label style={font=\small},
    title style={font=\small},
    legend style={font=\footnotesize, draw=black!20, fill=white,
                  fill opacity=0.92, text opacity=1, rounded corners=1pt},
    every axis plot/.append style={draw=black!35, line width=0.35pt, fill opacity=0.92},
    ymajorgrids, grid style={draw=black!10, line width=0.3pt},
    axis lines=left,
  },
}

\title{ARVA: Evaluating Geographic Robustness in Earth-Observation \texorpdfstring{\\}{} Foundation Models for Agricultural Deployment}

\author{Akshith Garapati}
\affiliation{\institution{Purdue University}
  \city{West Lafayette}
  \state{Indiana}
  \country{USA}}
\email{agarapat@purdue.edu}

\author{Rajiv Ranjan}
\affiliation{\institution{Plaksha University}
  \city{Mohali}
  \state{Punjab}
  \country{India}}
\email{rajiv.ranjan@plaksha.edu.in}

\author{Dharmendra Saraswat}
\affiliation{\institution{Purdue University}
  \city{West Lafayette}
  \state{Indiana}
  \country{USA}}
\email{saraswat@purdue.edu}

\author{David I. Inouye}
\affiliation{\institution{Purdue University}
  \city{West Lafayette}
  \state{Indiana}
  \country{USA}}
\email{dinouye@purdue.edu}

\renewcommand{\shortauthors}{Garapati et al.}

\begin{document}

\begin{abstract}
Earth-observation foundation models (EOFMs) are commonly evaluated with lightweight probes over frozen representations. Their geographic generalization is typically summarized by a single in-distribution to out-of-distribution (ID--OOD) gap, from a probe trained on source regions and tested on a held-out region. This gap depends on evaluation design and cannot tell deployers how to recover from a transfer failure. We introduce ARVA (Agricultural Robustness across Varied Areas), a protocol that scores probes on the same target-region test examples under three label scenarios: source labels only, a fixed budget mixing source and target labels, and target labels only. It also varies how held-out regions are defined, reports every region, and compares each EOFM representation with raw satellite inputs. We show that the ID--OOD gap misses key aspects of what a deployer needs. Target-region labels improve every setting, and replacing a quarter of a fixed label budget with them gains 1.6--14.8 points on four benchmarks and 7.1--17.7 on a fifth. The ID--OOD gap only partly predicts these gains. Beyond labels, the split definition moves scores by up to 20 points, benchmark averages hide near-zero regional performance, and learned representations do not consistently outperform raw inputs. We release ARVA's splits, cached embeddings, and evaluation harness.
\end{abstract}

\ccsdesc[500]{Computing methodologies~Machine learning}
\ccsdesc[300]{Applied computing~Earth and atmospheric sciences}
\ccsdesc[300]{General and reference~Evaluation}

\keywords{Earth-observation foundation models, geographic robustness, distribution shift, benchmarks, frozen representations}

\maketitle

\section{Introduction}
\label{sec:intro}

Geographic robustness is central to operational Earth observation (EO) because models are routinely deployed beyond the regions where training labels are available. This problem is especially visible in agriculture, one of the most mature application areas of EO, where crop types, growing calendars, and management practices vary geographically. Yet large-scale agricultural monitoring systems are expected to operate across regions with little locally labeled data \citep{weiss,worldcereal,alphaearth}.

EOFMs offer a potential solution because they are intended to produce representations that remain useful across tasks and regions \citep{presto,galileo,olmoearth,tessera} and can be used with a lightweight probe trained on those representations without updating the EOFM itself. This is particularly valuable when the deployment area is much larger than the region for which task-specific labels are available.

Operational EO already reflects this constraint, as the cost of full fine-tuning often leads deployers to favor lightweight adaptation and computationally tractable models over marginal accuracy gains \citep{worldcereal,muszynski,rapidadaptation,wildfirelora}. For example, WorldCereal selected the lightweight 800,000-parameter Presto partly to enable retraining without GPUs \citep{worldcereal-deployment}. A flood study chose a 26M-parameter EOFM over 410M--650M alternatives which were only about 2--5\% apart in accuracy, and a field-boundary study deployed an optimized U-Net over an EOFM due to a 27$\times$ difference in the rate of processing \citep{floodgfm,prue}.

\tikzset{
  arva/stage/.style={font=\bfseries\small, text=black, align=center,
    rounded corners=4pt, fill=cSteel!16, draw=cSteel!80!black, line width=.6pt,
    minimum width=3.12cm, minimum height=.62cm,
    text height=1.5ex, text depth=.35ex},
  arva/body/.style={font=\footnotesize, text=black!90, align=center},
  arva/small/.style={font=\footnotesize, text=black!85, align=center},
  arva/hairline/.style={draw=black!55, line width=.55pt},
  arva/flow/.style={-{Stealth[length=2.1mm,width=1.5mm]}, draw=black!75, line width=.85pt},
  arva/accent flow/.style={-{Stealth[length=2.1mm,width=1.5mm]}, draw=cOrange!80!black, line width=.95pt},
  arva/chip/.style={rounded corners=2.5pt, draw=black!60, fill=white,
    line width=.65pt, inner xsep=3.5pt, inner ysep=2.5pt, minimum width=2.0cm,
    font=\footnotesize, text=black, align=center},
  arva/score/.style={rounded corners=2pt, draw=cSteel!85!black, fill=cSteel!14,
    line width=.6pt, minimum width=.88cm, minimum height=.45cm,
    text height=1.5ex, text depth=.35ex,
    font=\footnotesize, text=black, align=center},
  arva/source probe/.style={circle, draw=cSage!70!black, fill=cSage!20,
    minimum size=.82cm, inner sep=0pt, line width=.85pt, font=\large,
    text=black, align=center},
  arva/mixed probe/.style={circle, draw=cOrange!80!black, fill=cOrange!20,
    minimum size=.82cm, inner sep=0pt, line width=.85pt, font=\large,
    text=black, align=center},
  arva/target probe/.style={circle, draw=cRust!75!black, fill=cRust!16,
    minimum size=.82cm, inner sep=0pt, line width=.85pt, font=\large,
    text=black, align=center}
}

\begin{figure*}[t]
\centering
\begin{tikzpicture}[node distance=3mm and 3mm]
  \node[arva/stage] (stage-input) {1. Verify inputs};
  \node[arva/stage,fill=cSage!20,draw=cSage!75!black,right=of stage-input]
    (stage-split) {2. Vary split};
  \node[arva/stage,fill=cOrange!20,draw=cOrange!80!black,right=of stage-split]
    (stage-cache) {3. Encode once};
  \node[arva/stage,fill=cRust!16,draw=cRust!75!black,right=of stage-cache]
    (stage-labels) {4. Permitted labels};
  \node[arva/stage,fill=cSteel!16,draw=cSteel!80!black,right=of stage-labels]
    (stage-eval) {5. Shared evaluation};

  \node[circle,draw=black!80,fill=white,minimum size=.94cm,line width=.85pt,
        font=\bfseries\footnotesize,text=black,align=center,below=15mm of stage-input]
        (task) {EO\\task};
  \node[circle,fill=black!9,minimum size=.60cm] (point) at ($(task)+(-.92,.80)$) {};
  \draw[black!80,line width=.55pt] ($(point)+(-.17,.05)$) -- ($(point)+(.17,.05)$);
  \foreach \dx in {-.12,-.04,.04,.12} \fill[cOrange!75!black] ($(point)+(\dx,-.07)$) circle (.026);
  \node[arva/small,below=1pt of point] {point};
  \node[circle,fill=cOrange!18,minimum size=.60cm] (parcel) at ($(task)+(.92,.80)$) {};
  \draw[black!80,line width=.55pt] ($(parcel)+(-.17,-.10)$) -- ($(parcel)+(-.05,.17)$)
    -- ($(parcel)+(.18,.04)$) -- ($(parcel)+(.07,-.17)$) -- cycle;
  \node[arva/small,below=1pt of parcel] {parcel};
  \node[circle,fill=cSage!18,minimum size=.60cm] (field) at ($(task)+(-.92,-.72)$) {};
  \path[fill=cSage!65,draw=cSage!50!black,line width=.5pt]
    ($(field)+(-.16,.02)$) .. controls +(0,.18) and +(-.08,.13) .. ($(field)+(.08,.14)$)
    .. controls +(.17,-.05) and +(.12,.06) .. ($(field)+(.13,-.09)$)
    .. controls +(-.12,-.10) and +(0,-.10) .. cycle;
  \node[arva/small,below=1pt of field] {field};
  \node[circle,fill=black!9,minimum size=.60cm] (tile) at ($(task)+(.92,-.72)$) {};
  \foreach \i in {-1,0,1}{\foreach \j in {-1,0,1}{
    \pgfmathtruncatemacro{\celltype}{mod(\i+2*\j+6,3)}
    \ifcase\celltype\fill[cSage!75]\or\fill[cOrange!75]\or\fill[black!35]\fi
      ($(tile)+(.09*\i-.036,.09*\j-.036)$) rectangle +(0.072,0.072);
  }}
  \node[arva/small,below=1pt of tile] {patch};
  \draw[arva/hairline] (task) -- (point) (task) -- (parcel) (task) -- (field) (task) -- (tile);
  \node[arva/body,below=11.5mm of task] {task $\times$ EOFM $\times$ input form};

  \coordinate (globe-center) at ($(stage-split.south)+(0,-1.48)$);
  \begin{scope}
    \clip (globe-center) circle (1.00cm);
    \fill[cSteel!12] (globe-center) circle (1.00cm);
    \draw[cSteel!60,line width=.4pt] (globe-center)
      ellipse [x radius=1.00cm,y radius=.30cm];
    \draw[cSteel!50,line width=.35pt] ($(globe-center)+(0,.38)$)
      ellipse [x radius=.91cm,y radius=.16cm];
    \draw[cSteel!50,line width=.35pt] ($(globe-center)+(0,-.38)$)
      ellipse [x radius=.91cm,y radius=.16cm];
    \draw[cSteel!60,line width=.4pt] (globe-center)
      ellipse [x radius=.33cm,y radius=1.00cm];
    \draw[cSteel!45,line width=.35pt] (globe-center)
      ellipse [x radius=.69cm,y radius=1.00cm];
    \fill[cSage!75!black,draw=white,line width=.28pt] ($(globe-center)+(-.56,.38)$) circle (.085);
    \fill[cSage!75!black,draw=white,line width=.28pt] ($(globe-center)+(-.29,-.34)$) circle (.085);
    \fill[cSage!75!black,draw=white,line width=.28pt] ($(globe-center)+(.55,.28)$) circle (.085);
    \fill[cRust!88!black,draw=white,line width=.32pt] ($(globe-center)+(.08,.33)$) circle (.10);
    \draw[white,opacity=.75,line width=.55pt] ($(globe-center)+(-.70,.67)$)
      arc[start angle=135,end angle=72,radius=.93cm];
  \end{scope}
  \draw[cSteel!85!black,line width=.85pt] (globe-center) circle (1.00cm);
  \fill[cSage!75!black] ($(globe-center)+(-.90,-1.20)$) circle (.06);
  \node[arva/small,text=cSage!48!black,anchor=west] at ($(globe-center)+(-.90,-1.20)$) {source};
  \fill[cRust!82!black] ($(globe-center)+(.16,-1.20)$) circle (.06);
  \node[arva/small,text=cRust!88!black,anchor=west] at ($(globe-center)+(.16,-1.20)$) {held out};
  \node[arva/body,below=14.5mm of globe-center] {\begin{tabular}{@{}l@{\hspace{6pt}}l@{}}stratified random & dataset-defined\\[2pt]geographic holdout & spatial clustering\end{tabular}};

  \node[arva/body,below=8mm of stage-cache] (models) {frozen EOFM\\or raw input};
  \node[arva/small,below=3mm of models] (encode-once) {transform once};
  \node[draw=black!80,fill=white,minimum width=1.58cm,minimum height=1.02cm,
        line width=.7pt,below=3mm of encode-once] (cache) {};
  \draw[arva/flow] (models) -- (encode-once) -- (cache);
  \foreach \x in {-.474,-.158,.158,.474}
    \draw[black!35,line width=.35pt] ($(cache.center)+(\x,-.51)$) -- ($(cache.center)+(\x,.51)$);
  \foreach \y in {-.255,0,.255}
    \draw[black!35,line width=.35pt] ($(cache.center)+(-.79,\y)$) -- ($(cache.center)+(.79,\y)$);
  \foreach \x/\y/\col in {-.63/.38/cSage,-.31/.13/cOrange,0/.38/cSteel,.31/-.13/cSage,.63/.13/cOrange,-.63/-.38/cSteel,0/-.13/cOrange,.63/-.38/cSage}
    \fill[\col!80] ($(cache.center)+(\x,\y)$) rectangle +(0.14,0.11);
  \node[arva/body,font=\bfseries\footnotesize,below=3mm of cache] {cached representations};

  \node[arva/chip,draw=cSage!62!black,below=7.5mm of stage-labels,xshift=-.45cm] (labels-s) {source labels};
  \node[arva/chip,draw=cOrange!75!black,below=5mm of labels-s] (labels-k) {fixed budget:\\source/target mix};
  \node[arva/chip,draw=cRust!66!black,below=5mm of labels-k] (labels-t) {target labels};
  \node[arva/source probe,right=3mm of labels-s] (fit-s) {$f_S$};
  \node[arva/mixed probe,right=3mm of labels-k] (fit-k) {$f_{B,f}$};
  \node[arva/target probe,right=3mm of labels-t] (fit-t) {$f_T$};
  \draw[arva/flow,draw=cSage!66!black] (cache.east) to[out=18,in=180] (labels-s.west);
  \draw[arva/accent flow] (cache.east) -- (labels-k.west);
  \draw[arva/flow,draw=cRust!72!black] (cache.east) to[out=-18,in=180] (labels-t.west);
  \draw[arva/hairline,-{Stealth[length=1.35mm]}] (labels-s) -- (fit-s);
  \draw[arva/hairline,-{Stealth[length=1.35mm]}] (labels-k) -- (fit-k);
  \draw[arva/hairline,-{Stealth[length=1.35mm]}] (labels-t) -- (fit-t);

  \node[ellipse,draw=cRust!72!black,fill=cRust!8,minimum width=1.62cm,minimum height=1.00cm,
        line width=.85pt,below=8mm of stage-eval,xshift=2.5mm,font=\bfseries\footnotesize,
        text=black,align=center] (target-test) {untouched\\target test};
  \draw[arva/flow] (fit-s.east) to[out=0,in=150] (target-test.north west);
  \draw[arva/flow] (fit-k.east) -- (target-test.west);
  \draw[arva/flow] (fit-t.east) to[out=0,in=210] (target-test.south west);
  \node[arva/small,below=1.5mm of target-test] (same-examples) {same examples};
  \node[arva/score,below=4mm of same-examples,xshift=-1.02cm] (score-ood) {OOD};
  \node[arva/score,right=2mm of score-ood] (score-k) {mixed};
  \node[arva/score,right=2mm of score-k] (score-t) {target};
  \draw[arva/hairline,-{Stealth[length=1.35mm]}] (target-test.south) -- (same-examples.north);
  \node[arva/body,below=3mm of score-k] {target-only gain\\fixed-budget gain};

  \coordinate (input-out) at ($(task.east)+(.40,0)$);
  \coordinate (split-in) at ($(globe-center)+(-1.18,0)$);
  \coordinate (split-out) at ($(globe-center)+(1.18,0)$);
  \coordinate (cache-in) at ($(cache.west)+(-.35,0)$);
  \draw[arva/flow] (input-out) to[out=0,in=180] (split-in);
  \draw[arva/flow] (split-out) to[out=-8,in=170] (cache-in);
\end{tikzpicture}
\Description{Five-stage diagram of the ARVA protocol: verify each EOFM's input pathway for a task, vary the split construction on a map of source and held-out regions, encode every example once into cached representations or raw inputs, train probes with no, limited, or only target-region labels, and score every route on one shared target-test set.}
\caption{ARVA varies split construction and label access while reusing cached representations and a shared target test set.}
\label{fig:pipeline}
\end{figure*}
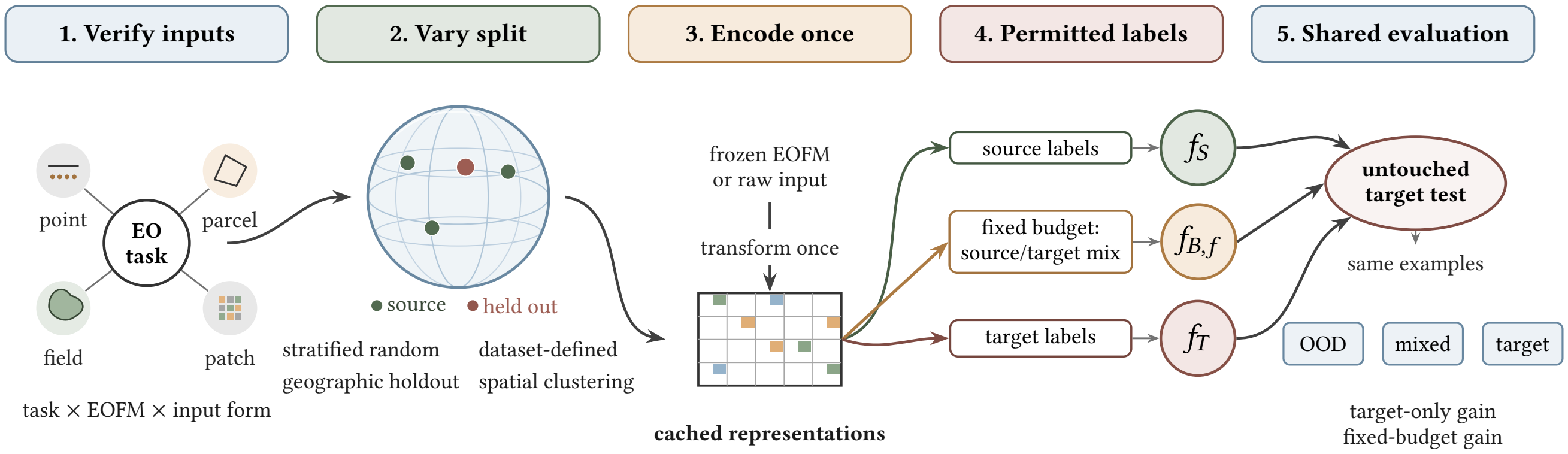
 
An EOFM can therefore be run once with its representations reused by many downstream probes. MOSAIKS demonstrated this pattern with precomputed satellite features while Google's AlphaEarth, Major TOM, and TESSERA now distribute global representations that can be downloaded as embedding products \citep{mosaiks,alphaearth,majortom,tessera}. Freezing most or all of an EOFM can also reduce adaptation cost without sacrificing accuracy in some deployments \citep{muszynski,rapidadaptation,wildfirelora}.

These practices motivate a narrow evaluation question: can a fixed EOFM representation support a downstream task in a new region? A common proxy is frozen probing, in which the EOFM remains fixed while a lightweight probe is trained on its representations \citep{geobench,pangaea,neucobench}. For geographic robustness, the probe is trained using labeled examples from the available regions and evaluated in a region excluded from training. The resulting in-distribution to out-of-distribution (ID--OOD) gap summarizes the geographic transfer of the representation \citep{earthshift,mmearthbench}.

This single number is difficult to compare when split construction, probe training, and reporting procedures differ. A recent audit of 152 papers found 46 disagreements of at least ten percentage points for the same model, benchmark, and nominal protocol \citep{corleysota}. Even when computed consistently, an ID--OOD gap shows only how much performance changed. It cannot show (i) whether benchmark averages hide severe regional failures, (ii) how much labels from the held-out region can recover, (iii) whether a conclusion survives a different definition of the held-out region, or (iv) whether the frozen representation improves on its raw satellite inputs.

We introduce ARVA, Agricultural Robustness across Varied Areas, an evaluation protocol for geographic OOD robustness of frozen EOFM representations in agriculture. Its scope is deliberately representation-level: every EOFM is run once and stays fixed, and every downstream model is a lightweight probe.

ARVA answers each of these four questions with one design choice. To answer (i), it reports every target region next to the benchmark mean, because an average over regions can hide a region where the probe fails. Question (ii) matters because a deployer rarely enters a new region without any labels, and even a small field campaign yields some labeled local examples. ARVA therefore scores probes trained under three label scenarios (source labels only, a fixed budget mixing source and target labels, and target labels only) on the same target-region test examples. The fixed budget replaces source labels with target labels one for one, so any gain comes from where the labels were collected, with their number held constant. ARVA repeats the evaluation under four split constructions to answer (iii), since a model choice that holds under only one definition of the held-out region is unreliable. For (iv), it trains the same probe on the raw satellite inputs, which shows whether the EOFM adds anything beyond them. ARVA also reports calibration, since a deployer acting on a probe's confidence needs it to remain reliable under shift.

We summarize our contributions as follows:
{\makeatletter\@beginparpenalty=10000\makeatother
\begin{itemize}
    \item \textbf{A fair geographic OOD evaluation protocol for probing frozen EOFMs.} To our knowledge, ARVA is the first agricultural EOFM protocol that measures how geographic transfer changes when target-region labels become available. It keeps the EOFM frozen, retrains the same probe design (one logistic regression with fixed hyperparameters) on each training set, and scores every label scenario on the same target test examples, so each comparison isolates one factor.
    \item \textbf{A broad agricultural benchmark for OOD evaluation of frozen EOFMs.} We run the protocol on five EOFMs and a raw-input control across four benchmarks that span binary classification, crop typing, and segmentation in global, cross-country, and within-country transfer, giving 20 settings, and replicate it on a fifth benchmark (SustainBench-Kenya).
    \item \textbf{Findings for downstream users of frozen EOFMs.} Replacing a quarter of a fixed label budget with target-region labels improves all 20 primary settings by 1.6--14.8 points, and the ID--OOD gap only partly predicts this gain. Split construction moves scores by up to 20.1 points among held-out splits alone, benchmark averages conceal near-zero regional performance, and frozen EOFM representations do not consistently outperform raw satellite inputs.
\end{itemize}}

We release the split implementations, cached embeddings, and evaluation harness needed to reproduce these comparisons and extend them to future EOFMs and benchmarks.\footnote{\url{https://github.com/akshithio/arva}}

\section{Related Work}
\label{sec:related}

\paragraph{EOFMs.} EOFMs span pixel-time-series, spatial, and multimodal designs, with different sensor inputs, temporal and spatial context, and pretraining objectives \citep{presto,galileo,olmoearth,tessera,agrifm}. These designs provide downstream predictors with different forms of information and geographic context.

\paragraph{EOFM Benchmarks.} GEO-Bench, PANGAEA, GEO-Bench-2, and NeuCo-Bench standardize downstream tasks, adaptation protocols, or reusable-embedding evaluation \citep{geobench,pangaea,geobench2,neucobench}. Robustness benchmarks expose distribution-shift failures: EarthShift evaluates geographic, temporal, sensor, scale, and source shifts; MMEarth-Bench provides random and Africa-held-out evaluations; and REOBench studies appearance and geometric corruptions \citep{earthshift,mmearthbench,reobench}. Together, these suites establish that EOFM performance degrades under shift, but a headline score leaves three factors open when choosing a frozen EOFM for a new agricultural region. A score under one definition of the held-out population may not hold under another, so ARVA varies the split construction (split variation in Table~\ref{tab:novelty}). A score without target-region labels does not show what such labels would recover, so ARVA compares probes trained with and without them on the same target test examples (target-label comparison). A score for one EOFM does not show whether it improves on the inputs it encodes, so ARVA trains the same probe on the raw satellite inputs (raw-input control).

\paragraph{Distribution shift and domain generalization.} WILDS established standardized evaluation for naturally occurring shifts, explicit domain metadata, and task-appropriate metrics, including worst-group metrics for some datasets and average held-out-domain metrics for others \citep{wilds}. ARVA adopts its domain-aware reporting and reports worst-region performance next to the mean, because a mean over regions can hide a region where the probe fails. Effective-robustness work instead asks whether OOD performance is higher or lower than expected from ID performance across models \citep{miller}; ARVA compares label access on a fixed target test set. DomainBed showed that carefully tuned empirical risk minimization matched or exceeded the evaluated domain-generalization methods on average \citep{domainbed}. We therefore use ERM as our primary training baseline. Table~\ref{tab:novelty} compares these protocol components across EOFM evaluation suites, where ``part.'' marks a component reported only in supplementary analyses or for a single fixed setting.

\begin{table}[!ht]
  \centering
  \caption{Protocol components in related EOFM evaluation suites.}
  \label{tab:novelty}
  \small
  \setlength{\tabcolsep}{2pt}
  \renewcommand{\arraystretch}{1.08}
  \begin{tabular}{@{}lccccc@{}}
    \toprule
    Suite &
    \shortstack{frozen\\EOFM} &
    \shortstack{split\\variation} &
    \shortstack{target-label\\comparison} &
    \shortstack{worst-\\region} &
    \shortstack{raw-input\\control} \\
    \midrule
    GEO-Bench-2    & part. & no    & no & no  & no \\
    PANGAEA        & yes   & no    & no & no  & no \\
    NeuCo-Bench    & yes   & no    & no & no  & no \\
    EarthShift     & part. & part. & no & no  & no \\
    MMEarth-Bench  & part. & part. & no & no  & no \\
    \textbf{ARVA} & \textbf{yes} & \textbf{yes} & \textbf{yes} & \textbf{yes} & \textbf{yes} \\
    \bottomrule
  \end{tabular}
\end{table}

\paragraph{Calibration under shift.} Predictive confidence can be miscalibrated, and uncertainty estimates can deteriorate under dataset shift, although their behavior depends on architecture and calibration method \citep{guo,ovadia,minderer}. We therefore evaluate calibration under geographic shift alongside predictive performance by reporting top-label expected calibration error, shared-class Brier score and negative log-likelihood, and unsupported target-class prevalence.

\FloatBarrier

\section{Experimental Design}
\label{sec:design}
\label{sec:protocol}

\subsection{Protocol Overview}

ARVA has two levels of comparison: a \emph{split-construction comparison} and a \emph{label-access comparison}. A \emph{split} specifies which examples form the training, validation, and test populations, while a split construction specifies the rule used to make that assignment. Both comparisons are defined over a \emph{source} population, from which probe-training labels are ordinarily drawn, and a \emph{target} population, on which performance is evaluated.

Figure~\ref{fig:pipeline} summarizes the protocol. All comparisons use frozen probing: the EOFM remains fixed, the same probe design is retrained on each training set, and every downstream comparison reuses the cached representations, adding only probe-level computation rather than another encoding pass. We compare different split constructions by training a source-only probe under each split and measuring how performance changes when the source and target populations are defined differently.

The label-access comparison is run within each geographic holdout, where target examples are further divided into two subsets: an 80\% target-label pool, whose labels may be used for probe training, and a disjoint 20\% target-test set used only for evaluation.  The probes for the three label scenarios (source-only, mixed-label, and target-only) are evaluated on the same target-test examples, so only the origin and proportion of their training labels change. Both comparisons include the raw-input control, and the geographic holdout is scored separately in every target region.

\subsection{Evaluation Scope}

We select datasets and EOFMs to cover the principal sources of variation that could affect conclusions about geographic robustness, namely task type, geographic scale, evaluation unit, sensor requirements, representation structure, and pretraining domain.

\paragraph{Datasets.}
A dataset is included only if it defines an agricultural prediction task, provides geographic metadata sufficient to construct reproducible target populations, and can be evaluated with multiple EOFMs under a common frozen-representation protocol. We therefore evaluate CropHarvest \citep{cropharvest}, EuroCropsML \citep{eurocropsml}, BreizhCrops \citep{breizhcrops}, and PASTIS-R \citep{pastisr}, and we replicate the protocol on SustainBench-Kenya \citep{sustainbench} as a fifth benchmark (Section~\ref{sec:kenya}).

For each benchmark, we construct rotating geographic holdouts in which one domain serves as the target and the remaining domains form the source population after a specified distance purge. Source examples are partitioned 80/10/10 into training, validation, and source-test sets, while target examples are partitioned 80/20 into a label-access pool and an untouched test set. Table~\ref{tab:benchmark-scope} summarizes the tasks, target domains, evaluation units, class counts, and dataset sizes; exact sample counts for each target rotation appear in Appendix Table~\ref{tab:geographic-counts}. An \emph{evaluation unit} is the smallest independently assigned item, which is a sample's or parcel's time series or a spatial patch. Although PASTIS-R is scored at the pixel level, its patches rather than individual pixels are split and counted against the labeling budget. 
\begin{table*}[t]
    \centering
    \caption{Agricultural datasets and primary geographic holdouts.}
    \label{tab:benchmark-scope}
    \small
    \setlength{\tabcolsep}{6pt}
    \begin{tabular}{@{}p{.17\textwidth}p{.14\textwidth}p{.23\textwidth}p{.11\textwidth}cr@{}}
        \toprule
        Benchmark & Task / metric & Rotating OOD target & Evaluation unit & Classes & Total \\
        \midrule
        CropHarvest \citep{cropharvest} & binary crop / F1 & 11 named regions; 50\,km purge & sample series & 2 & 67.7k \\
        EuroCropsML \citep{eurocropsml} & crop type / macro-F1 & 3 countries; 25\,km purge & parcel series & 40 & 706.7k \\
        BreizhCrops \citep{breizhcrops} & crop type / macro-F1 & 4 regional folds; 5\,km purge & parcel series & 9 & 608.3k \\
        PASTIS-R \citep{pastisr} & segmentation / mIoU & 4 Sentinel-2 tile groups; 2\,km purge & spatial patch & 19 & 2,433 \\
        SustainBench-Kenya \citep{sustainbench} & crop type / macro-F1 & 3 counties; no coordinates or purge & field series & 9 & 5,685 \\
        \bottomrule
    \end{tabular}
\end{table*}

\begin{table*}[t]
    \centering
    \caption{Frozen representations evaluated on each dataset.}
    \label{tab:model-scope}
    \footnotesize
    \setlength{\tabcolsep}{5pt}
    \begin{tabular}{@{}llllrl@{}}
        \toprule
        EOFM & Representation context & Native input families & Pretraining scope & Dim. & Evaluated datasets \\
        \midrule
        Presto \citep{presto} & pixel time series & S1/S2, ERA5, SRTM & general EO & 128 & all datasets \\
        OlmoEarth \citep{olmoearth} & $1{\times}1$ or spatial patch & S2/S1, Landsat & general EO & 768 & all datasets \\
        Galileo \citep{galileo} & pixel or spatial patch & S1/S2, ERA5, SRTM & general EO & 768 & all datasets \\
        TESSERA \citep{tessera} & pixel time series & S2 L2A, S1 RTC & global EO & 128 & all except CropHarvest \\
        AgriFM \citep{agrifm} & spatial patch & S2 & agriculture & 1024 & PASTIS-R \\
        \bottomrule
    \end{tabular}
\end{table*}

\paragraph{EOFMs.}
 An EOFM is included only if it has public weights and a documented pathway for extracting fixed representations. Within these constraints, we favor complementary over redundant selections, while retaining widely evaluated models and benchmarks that connect our results to prior literature.  We evaluate \textbf{Presto} \citep{presto}, \textbf{OlmoEarth} \citep{olmoearth}, \textbf{Galileo} \citep{galileo}, \textbf{TESSERA} \citep{tessera}, and \textbf{AgriFM} \citep{agrifm}. Table~\ref{tab:model-scope} lists the datasets evaluated with each representation. Each benchmark retains at least three learned representations plus a raw-input control.

The resulting suite of datasets and EOFMs spans binary classification, multi-class crop typing, and semantic segmentation; global, cross-country, and within-country transfer; point-time-series and spatial representations; Sentinel-2-only and multimodal pretraining; and general-purpose and agriculture-specific models with embedding dimensions from 128 to 1024. We exclude incompatible model--dataset pairings and list them in Appendix~\ref{sec:compat}. 

\subsection{Split Constructions}
\label{sec:split-constructions}

ARVA evaluates four split constructions, each defining a different relationship between the training and test populations while holding the frozen EOFM, probe design, metric, and probe-selection procedure fixed. The \emph{stratified random split} draws all partitions from the same geographic population and provides an in-distribution reference. The \emph{dataset-defined split} preserves each dataset's released partitions and provides a conventional task reference, but is not assumed to measure geographic transfer.

\begin{figure}[t]
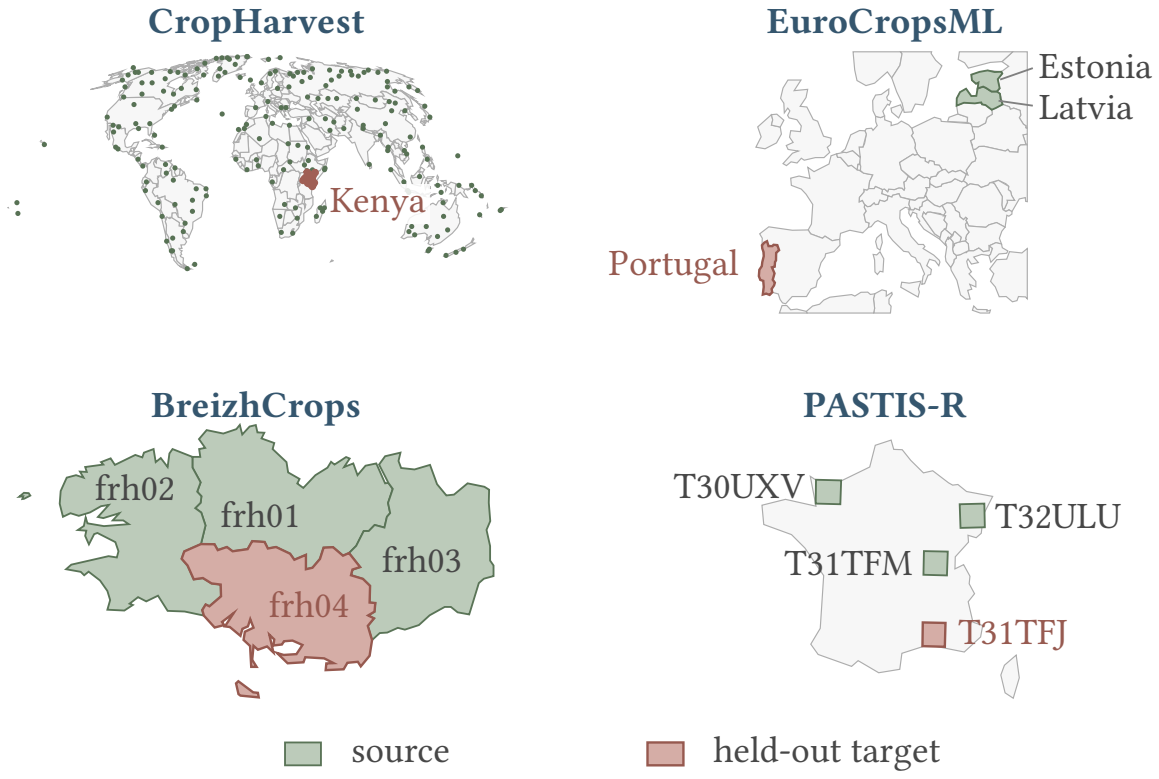

  \centering

  \Description{Four maps of realized geographic holdouts with source and held-out regions marked: CropHarvest with Kenya held out, EuroCropsML with Portugal held out, BreizhCrops with fold frh04 held out, and PASTIS-R with Sentinel-2 tile T31TFJ held out.}
  \caption{Example geographic holdouts using realized coordinates and administrative or Sentinel-2 tile boundaries.}
  \label{fig:split-realizations}
\end{figure}

The \emph{geographic holdout} rotates an interpretable named region, regional fold, or Sentinel-2 tile group as the target; the remaining regions form the source population, and the target is divided into a label pool and a disjoint test set. This is the primary geographic-transfer construction and the one used for label-access comparisons. The \emph{spatial clustering split} instead derives targets from coordinates and holds each cluster out without using its labels, testing sensitivity to another definition of spatial separation. Geographic and spatial holdouts remove nearby source examples before source partitioning to reduce geographic leakage. These constructions therefore answer distinct questions rather than providing interchangeable estimates of geographic robustness. Figure~\ref{fig:split-realizations} shows one realized geographic holdout per primary benchmark.

\subsection{Probes, Metrics, and Uncertainty}

Every representation uses the same probe with identical method hyperparameters, an L2-regularized logistic regression with strength $\lambda = 1/C = 1$ ($C = 1$ in scikit-learn), preceded by standardization fit on the probe's own training rows. Class weights are inverse to class frequency, $w_i = n/(K n_{y_i})$ \citep{kingzeng}. The solver is liblinear for the binary task and lbfgs for the multiclass and per-pixel tasks, with at most 20,000 iterations and tolerance $10^{-5}$; every fit converged. A single fixed $\lambda$ keeps the protocol tractable, and Section~\ref{sec:checks} shows that selecting it per probe leaves the conclusions about gaps, gains, and raw inputs unchanged.

Data hyperparameters are set per benchmark rather than per representation. Source-only and complete-pool probes use the full training partition, fixed-budget probes use $B_d$ units (Section~\ref{sec:rq2}), and PASTIS-R probes use at most 50k pixels per partition, drawn deterministically within patches so that paired routes see identical pixels. Each of the eight seeds sets split membership, label-draw order, and the probe's random state. CropHarvest uses F1 at a threshold selected on non-target validation data; multiclass tasks use macro-F1 with an argmax decision; and segmentation uses mIoU. All three lie in $[0,1]$, and a difference of .01 is one point.

ARVA reports mean and worst-region performance separately. Top-label ECE is computed over all target test examples. Shared-class ECE, Brier score, and NLL are restricted to examples whose true class is supported by the fitted probe; union-label Brier score pads probabilities over the union of train and test classes. The count and prevalence of unsupported target classes are reported separately, and full-label NLL is unavailable when any exist.

Target region is the unit of aggregation. Paired effects are computed within target and seed, averaged across the eight seeds within each target, and then aggregated with equal target-region weight. Two summaries answer different questions. A within-region test, a paired $t$ interval over the eight seeds in each region combined with equal region weight, asks whether an effect is nonzero on the evaluated regions. An across-region summary describes how much the effect varies between regions. It is a 95\% bootstrap interval over target regions for CropHarvest's 10--11 targets, and the minimum, median, and maximum of the region means for benchmarks with three or four targets, which are too few for a region bootstrap.

\FloatBarrier

\section{Research Questions and Results}
\label{sec:results}

We organize the results around four questions a deployer faces when transferring a frozen EOFM to a new region, one for each limitation of the ID--OOD gap named in Section~\ref{sec:intro}.

\subsection{RQ1: How Much Does Performance Drop in a Held-Out Region?}

\paragraph{Motivation.}
The ID--OOD gap is the standard summary of geographic robustness, so we first measure it under one controlled protocol. A deployer also needs to know whether a benchmark mean hides regions where the probe fails.

\paragraph{Experiment.}
For every evaluated setting and benchmark, we compare the stratified-random ID score with the source-only geographic-holdout score under the same probe design, metric, and probe-selection procedure. The resulting conventional ID--OOD gap measures the reported degradation under the geographic holdout rather than identifying its cause. The two training sets also differ in size, though only modestly on CropHarvest, where the geographic source pool is 83--99\% of the stratified training set (Appendix Table~\ref{tab:geographic-counts}); RQ2's fixed-budget comparison removes this difference by holding the label count constant. We also compare each benchmark mean with its worst target-region score.

\begin{table*}[t]
  \caption{Geographic transfer and mitigation with target-region labels, scored on the 20\% target-test portion of each region. CropHarvest's OOD score and drop average all 11 targets, and its other columns average the 10 allocation-eligible ones.}
  \label{tab:decomp}
  \centering
  \small
  \setlength{\tabcolsep}{5pt}
  \begin{tabular}{@{}llrrrrrr@{}}
    \toprule
    & & \multicolumn{2}{c}{Without target labels} &
    \multicolumn{2}{c}{Target-only training} &
    \multicolumn{2}{c}{Fixed-budget gain} \\
    \cmidrule(lr){3-4}\cmidrule(lr){5-6}\cmidrule(l){7-8}
    Benchmark & Representation & OOD score & ID$-$OOD drop & Score & Gain & 25\% target & 100\% target \\
    \midrule
    CropHarvest & Presto & .708 & .170 & .874 & .193 & .144 & .239 \\
     & OlmoEarth & .743 & .140 & .885 & .164 & .123 & .211 \\
     & Galileo & \textbf{.772} & .125 & \textbf{.891} & .141 & .148 & .196 \\
     \rowcolor{black!5} & Raw & .649 & .197 & .863 & .248 & .086 & .217 \\
    \midrule
    EuroCropsML & Presto & .065 & .136 & .165 & .100 & .061 & .101 \\
     & OlmoEarth & .088 & .187 & .230 & .142 & .076 & .139 \\
     & Galileo & .084 & .197 & \textbf{.231} & .147 & .089 & .145 \\
     & TESSERA & \textbf{.100} & .142 & .205 & .106 & .061 & .109 \\
     \rowcolor{black!5} & Raw & .078 & .150 & .191 & .113 & .058 & .114 \\
    \midrule
    BreizhCrops & Presto & .372 & .080 & .493 & .121 & .071 & .118 \\
     & OlmoEarth & .511 & .074 & \textbf{.609} & .098 & .047 & .095 \\
     & Galileo & .504 & .065 & .570 & .067 & .050 & .069 \\
     & TESSERA & \textbf{.550} & .017 & .594 & .044 & .016 & .040 \\
     \rowcolor{black!5} & Raw & .504 & .048 & .581 & .077 & .043 & .079 \\
    \midrule
    PASTIS-R & Presto & .129 & .214 & .270 & .142 & .102 & .141 \\
     & OlmoEarth & .229 & .168 & .328 & .099 & .075 & .104 \\
     & Galileo & .181 & .136 & .254 & .073 & .060 & .088 \\
     & TESSERA & \textbf{.285} & .171 & \textbf{.372} & .087 & .074 & .107 \\
     & AgriFM & .066 & .046 & .096 & .030 & .018 & .030 \\
     \rowcolor{black!5} & Raw & .211 & .201 & .330 & .119 & .100 & .151 \\
    \midrule
    SustainBench- & Presto & .195 & .183 & .316 & .121 & .071 & .131 \\
    Kenya & OlmoEarth & .222 & .249 & \textbf{.394} & .172 & .104 & .171 \\
     & Galileo & .221 & .227 & .378 & .158 & .089 & .159 \\
     & TESSERA & \textbf{.237} & .200 & .373 & .136 & .095 & .145 \\
     \rowcolor{black!5} & Raw & .118 & .352 & .381 & .263 & .177 & .248 \\
    \bottomrule
  \end{tabular}
\end{table*}

\paragraph{Results.}
Table~\ref{tab:decomp} shows lower geographic-holdout performance in all 20 settings, with gaps from .017 to .214 on the 20\% target-test portion; scoring the source-only probe on the whole target region gives .017 to .216 (Appendix Table~\ref{tab:ci}). Every gap is positive in the within-region test ($p < .0001$), and on EuroCropsML, BreizhCrops, and PASTIS-R it is significant in every region.

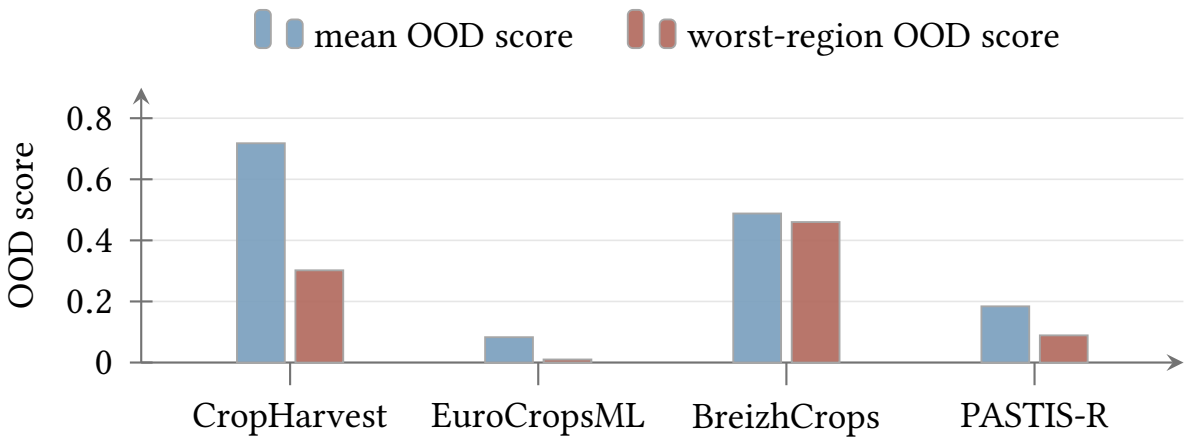
\begin{figure}[t]
  \centering
  \begin{tikzpicture}
    \begin{axis}[mutedaxis, height=3.4cm, ybar, bar width=9pt,
      enlarge x limits=0.2, ymin=0, ymax=0.9,
      symbolic x coords={CropHarvest,EuroCropsML,BreizhCrops,PASTIS-R},
      xtick=data, xticklabels={CropHarvest,EuroCropsML,BreizhCrops,PASTIS-R}, x tick label style={font=\footnotesize},
      ylabel={OOD score}, label style={font=\footnotesize},
      legend style={at={(0.5,1.04)}, anchor=south, draw=none, legend columns=2, /tikz/every even column/.append style={column sep=8pt}}, legend cell align=left]
      \addplot[fill=cSteel] coordinates {(CropHarvest,0.718) (EuroCropsML,0.083) (BreizhCrops,0.488) (PASTIS-R,0.184)};
      \addplot[fill=cRust]  coordinates {(CropHarvest,0.302) (EuroCropsML,0.010) (BreizhCrops,0.460) (PASTIS-R,0.089)};
      \legend{mean OOD score, worst-region OOD score}
    \end{axis}
  \end{tikzpicture}
  \Description{Bar chart of mean and worst-region source-only scores under the geographic holdout for the four primary benchmarks. Means are .718, .083, .488, and .184 for CropHarvest, EuroCropsML, BreizhCrops, and PASTIS-R; worst-region means are .302, .010, .460, and .089.}
  \caption{Mean and worst-region OOD performance.}
  \label{fig:worst}
\end{figure}

Aggregate performance also obscures regional variation. Averaged over evaluated settings, mean OOD performance is .718, .083, .488, and .184 across CropHarvest, EuroCropsML, BreizhCrops, and PASTIS-R, while the corresponding mean worst-region scores are .302, .010, .460, and .089 (Figure~\ref{fig:worst}). EuroCropsML's worst-region score is .002--.014 across settings.

\researchanswer{1}{Performance drops substantially in held-out regions. The drop appears in all 20 OOD settings, by amounts that differ more than tenfold (1.7--21.4 points), and benchmark means conceal severe regional failures, including near-zero performance on EuroCropsML.}

\subsection{RQ2: How Much Do Target-Region Labels Help?}
\label{sec:rq2}

\paragraph{Motivation.}
A deployer can usually label some examples in the new region, and must decide whether that effort beats the default of training on other regions' labels alone. We therefore measure what target-region labels add over using none, and over the same number of source-region labels.

\paragraph{Experiment.}
All label-access comparisons use the geographic holdout defined in Section~\ref{sec:split-constructions}. Let $S$ and $T$ denote the available source- and target-region training pools. Complete-pool source-only, target-only, and combined probes are scored on the same untouched target test examples; these are finite-sample references, not oracles or universal ceilings. The target-only gain measures how region-specific training changes target performance and is distinct from the conventional ID--OOD gap in RQ1. To isolate label origin from training-set size, the controlled experiment defines one feasible budget per benchmark,
\begin{equation}
    B_d = \min_{r,s}\left\{N_{S,d,r,s},N_{T,d,r,s}\right\},
    \label{eq:allocation-budget}
\end{equation}
over eligible target regions $r$ and seeds $s$. For $f\in\{0,.25,.5,.75,1\}$ and $k_f=\lfloor fB_d+0.5\rfloor$, we train
\begin{equation}
    M\!\left(S_{B_d-k_f}\cup T_{k_f}\right),
    \label{eq:allocation-route}
\end{equation}
holding the total number of labeled units fixed while changing their regional source. Label-blind nested orders select the same units across representations. Eligible targets must support all fractions and seeds, contain at least 50 units in both pools, and retain a valid target test set; a benchmark must retain at least three targets. PASTIS-R counts patches, not pixels. Appendix~\ref{sec:allocation-eligibility} gives the deterministic eligibility audit.

For operational context, we separately retain the complete source pool and add $k\in\{5,10,25,50\}$ target units. Because this route increases the total training size, we report it separately from the fixed-budget test.

\paragraph{Results.}

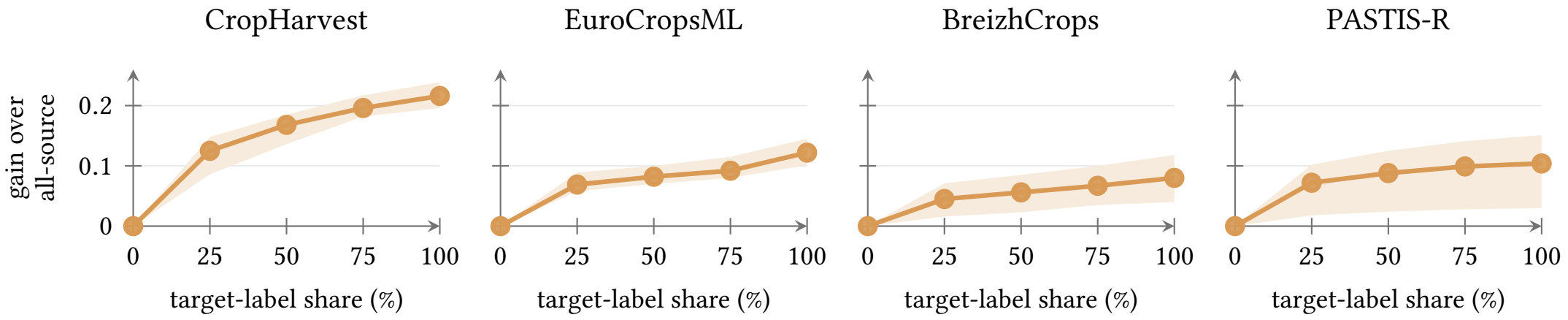
\begin{figure*}[t]
  \centering
  \begin{tikzpicture}
    \begin{groupplot}[group style={group size=4 by 1, horizontal sep=0.55cm}, mutedaxis,
      width=.245\textwidth, height=3.0cm, xmin=0, xmax=100, xtick={0,25,50,75,100},
      ymin=0, ymax=.26, ytick={0,.1,.2},
      xlabel={target-label share (\%)}, ylabel={gain over\\all-source}, ylabel style={align=center},
      title style={font=\small, text height=1.5ex, text depth=.3ex}, label style={font=\footnotesize},
      tick label style={font=\footnotesize}, scaled y ticks=false]
      \nextgroupplot[title={CropHarvest}]
        \addplot[name path=cu,draw=none] coordinates {(0,0)(25,.148)(50,.185)(75,.217)(100,.239)};
        \addplot[name path=cl,draw=none] coordinates {(0,0)(25,.086)(50,.136)(75,.182)(100,.196)};
        \addplot[cOrange!20,draw=none] fill between[of=cu and cl];
        \addplot[cOrange,very thick,mark=*] coordinates {(0,0)(25,.125)(50,.168)(75,.196)(100,.216)};
      \nextgroupplot[title={EuroCropsML}, ylabel={}, yticklabels={,,}]
        \addplot[name path=eu,draw=none] coordinates {(0,0)(25,.089)(50,.100)(75,.115)(100,.145)};
        \addplot[name path=el,draw=none] coordinates {(0,0)(25,.058)(50,.070)(75,.080)(100,.101)};
        \addplot[cOrange!20,draw=none] fill between[of=eu and el];
        \addplot[cOrange,very thick,mark=*] coordinates {(0,0)(25,.069)(50,.082)(75,.092)(100,.122)};
      \nextgroupplot[title={BreizhCrops}, ylabel={}, yticklabels={,,}]
        \addplot[name path=bu,draw=none] coordinates {(0,0)(25,.071)(50,.085)(75,.100)(100,.118)};
        \addplot[name path=bl,draw=none] coordinates {(0,0)(25,.016)(50,.023)(75,.035)(100,.040)};
        \addplot[cOrange!20,draw=none] fill between[of=bu and bl];
        \addplot[cOrange,very thick,mark=*] coordinates {(0,0)(25,.045)(50,.056)(75,.067)(100,.080)};
      \nextgroupplot[title={PASTIS-R}, ylabel={}, yticklabels={,,}]
        \addplot[name path=pu,draw=none] coordinates {(0,0)(25,.102)(50,.125)(75,.141)(100,.151)};
        \addplot[name path=pl,draw=none] coordinates {(0,0)(25,.018)(50,.024)(75,.028)(100,.030)};
        \addplot[cOrange!20,draw=none] fill between[of=pu and pl];
        \addplot[cOrange,very thick,mark=*] coordinates {(0,0)(25,.072)(50,.088)(75,.099)(100,.104)};
    \end{groupplot}
  \end{tikzpicture}
  \Description{Four line charts, one per primary benchmark, of the gain over an all-source probe as the target-label share of a fixed budget rises from 0 to 100 percent. Every curve rises monotonically. Mean gains at 25 and 100 percent are .125 and .216 for CropHarvest, .069 and .122 for EuroCropsML, .045 and .080 for BreizhCrops, and .072 and .104 for PASTIS-R; shaded bands show the range across representations.}
  \caption{Fixed-budget label allocation. Lines are equal-setting means; bands are min--max ranges.}
  \label{fig:decomp}
\end{figure*}

Table~\ref{tab:decomp} reports source-only OOD scores and the RQ1 ID--OOD gaps alongside complete-pool target-only scores, their gains, and the gain over the all-source probe at a fixed budget when 25\% or all of its source labels become target labels. Because that all-source probe sees only $B_d$ units, 232 samples on CropHarvest, a fixed-budget gain can exceed the complete-pool target-only gain. Bold marks the best learned score in each benchmark. Figure~\ref{fig:decomp} gives the complete fixed-budget allocation curve, averaged over settings, with bands spanning the setting means. Effects are paired within target region and seed; Appendix Table~\ref{tab:ci} gives each setting's worst region, across-region summary, and within-region test.

Complete-pool target-only training improves the target score in all 20 settings by .030--.248. The absolute target-only score can nevertheless remain low: it is .165--.231 on EuroCropsML and .096--.372 on PASTIS-R, while EuroCropsML's worst shared-class regional score remains at or below .018.

\begin{figure}[!t]
  \centering
  \begin{tikzpicture}
    \begin{groupplot}[
      group style={group size=1 by 3, vertical sep=1.08cm}, scale only axis,
      width=.82\columnwidth, axis lines=left,
      tick label style={font=\footnotesize}, xmajorgrids, grid style={black!8},
      title style={font=\small, yshift=-3pt, text height=1.5ex, text depth=.3ex}, clip=false]
    \nextgroupplot[title={EuroCropsML (macro-F1)}, height=1.3cm, xmin=0, xmax=.24, xtick={0,.1,.2},
      ytick={1,2,3}, yticklabels={Estonia,Latvia,Portugal}, ymin=.5, ymax=3.5]
      \addplot[only marks,mark=*,mark size=1.7pt,cRust] coordinates {(.1172,1)(.1214,2)(.0102,3)};
      \addplot[only marks,mark=square*,mark size=1.7pt,cSage] coordinates {(.2075,1)(.2071,2)(.1991,3)};
      \draw[cOrange,line width=1.1pt,-{Stealth[length=1.4mm]}] (axis cs:.1172,1)--(axis cs:.2075,1);
      \draw[cOrange,line width=1.1pt,-{Stealth[length=1.4mm]}] (axis cs:.1214,2)--(axis cs:.2071,2);
      \draw[cOrange,line width=1.1pt,-{Stealth[length=1.4mm]}] (axis cs:.0102,3)--(axis cs:.1991,3);
    \nextgroupplot[title={BreizhCrops (macro-F1)}, height=1.7cm, xmin=.44, xmax=.61, xtick={.45,.50,.55,.60},
      ytick={1,2,3,4}, yticklabels={frh01,frh02,frh03,frh04}, ymin=.5, ymax=4.5]
      \addplot[only marks,mark=*,mark size=1.7pt,cRust] coordinates {(.5185,1)(.4879,2)(.4721,3)(.4736,4)};
      \addplot[only marks,mark=square*,mark size=1.7pt,cSage] coordinates {(.5616,1)(.5640,2)(.5510,3)(.6009,4)};
      \draw[cOrange,line width=1.1pt,-{Stealth[length=1.4mm]}] (axis cs:.5185,1)--(axis cs:.5616,1);
      \draw[cOrange,line width=1.1pt,-{Stealth[length=1.4mm]}] (axis cs:.4879,2)--(axis cs:.5640,2);
      \draw[cOrange,line width=1.1pt,-{Stealth[length=1.4mm]}] (axis cs:.4721,3)--(axis cs:.5510,3);
      \draw[cOrange,line width=1.1pt,-{Stealth[length=1.4mm]}] (axis cs:.4736,4)--(axis cs:.6009,4);
    \nextgroupplot[title={PASTIS-R (mIoU)}, height=1.7cm, xmin=.05, xmax=.34, xtick={.1,.2,.3},
      ytick={1,2,3,4}, yticklabels={T30UXV,T31TFJ,T31TFM,T32ULU}, ymin=.5, ymax=4.5]
      \addplot[only marks,mark=*,mark size=1.7pt,cRust] coordinates {(.1733,1)(.0887,2)(.2433,3)(.2289,4)};
      \addplot[only marks,mark=square*,mark size=1.7pt,cSage] coordinates {(.2877,1)(.1791,2)(.3000,3)(.3335,4)};
      \draw[cOrange,line width=1.1pt,-{Stealth[length=1.4mm]}] (axis cs:.1733,1)--(axis cs:.2877,1);
      \draw[cOrange,line width=1.1pt,-{Stealth[length=1.4mm]}] (axis cs:.0887,2)--(axis cs:.1791,2);
      \draw[cOrange,line width=1.1pt,-{Stealth[length=1.4mm]}] (axis cs:.2433,3)--(axis cs:.3000,3);
      \draw[cOrange,line width=1.1pt,-{Stealth[length=1.4mm]}] (axis cs:.2289,4)--(axis cs:.3335,4);
    \end{groupplot}
    \node[anchor=north,font=\footnotesize,yshift=-.42cm] at (group c1r3.south) {\tikz\filldraw[cRust] circle(1.6pt);~source-only OOD \quad
      \tikz\filldraw[cSage] (-1.4pt,-1.4pt) rectangle (1.4pt,1.4pt);~target-only};
  \end{tikzpicture}
  \captionsetup{belowskip=-7pt}
  \Description{Three dot-and-arrow panels for EuroCropsML, BreizhCrops, and PASTIS-R showing, for each target region, the source-only score rising to the higher complete-pool target-only score. The largest rise is Portugal on EuroCropsML, from .010 to .199.}
  \caption{Source-only and target-only scores by region.}
  \label{fig:perregion}
\end{figure}
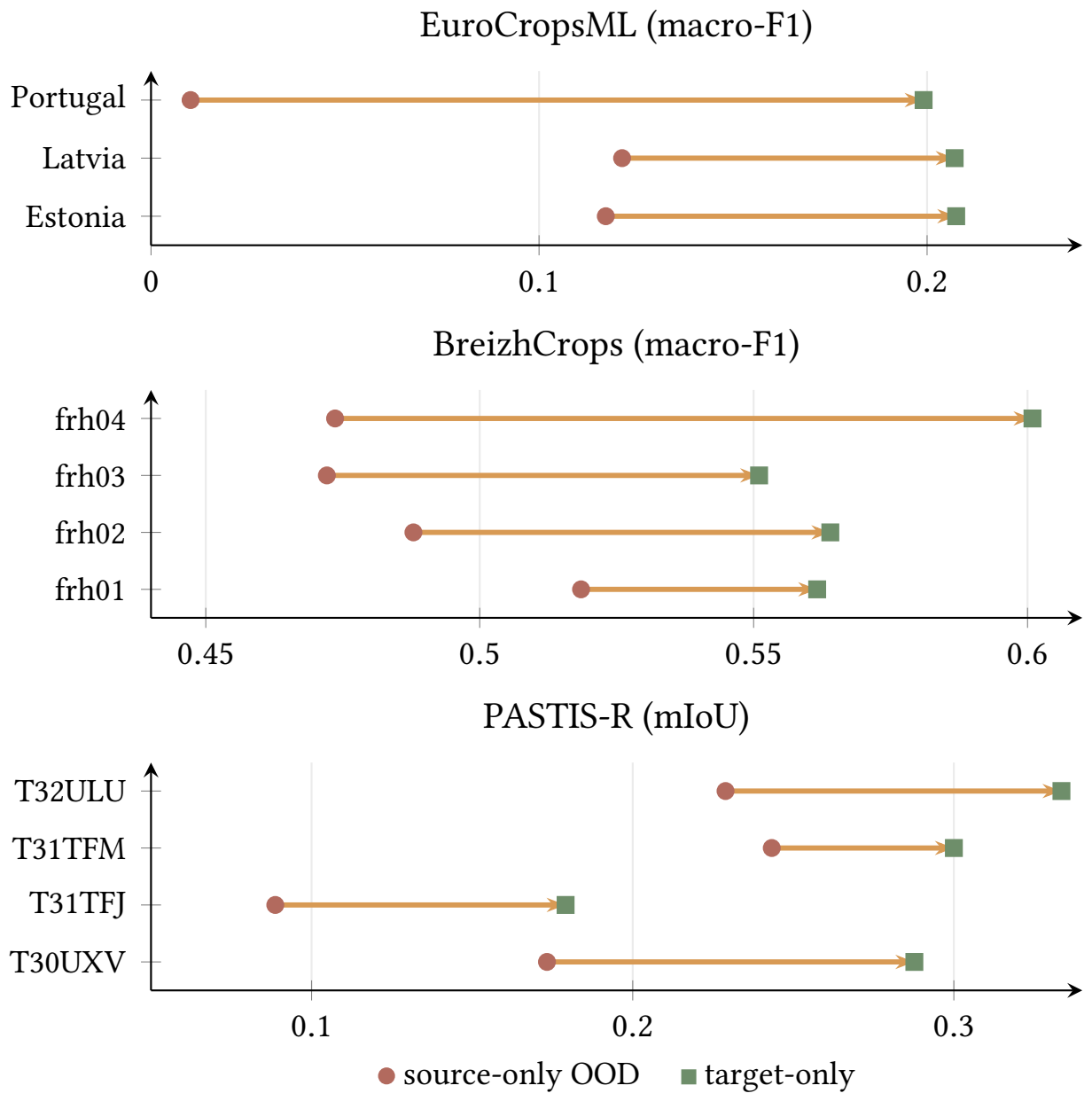

Figure~\ref{fig:perregion} gives the target-level view, averaged over representations, for the three multiclass and segmentation benchmarks. The complete-pool target-only score exceeds the source-only score in every displayed region, but the size of the change varies substantially across regions.

The fixed-budget curve quantifies how much label origin matters without adding training examples. Every nonzero target fraction improves all 20 settings. Replacing 25\% of the budget yields gains from .016 to .148, positive in the within-region test in all 20 settings ($p < .0001$) and significant in every region of EuroCropsML, BreizhCrops, and PASTIS-R; replacing the full budget yields .030 to .239. The all-target route is best in all 20 settings.

The first quarter of the reallocation already delivers 56--69\% of the full gain (Figure~\ref{fig:decomp}). ARVA counts labels in each benchmark's own unit and reports the whole curve, so a deployer can weigh this relative value of target labels against their relative cost.

\paragraph{Clustered acquisition.} Random target sampling estimates the expected value of labels drawn from a region, whereas real collection is often spatially concentrated. We therefore repeated the allocation with target labels drawn cluster by cluster from 20 spatial $k$-means cells of each target pool, taking whole cells in a label-blind random order with the budget, source labels, and target test unchanged. The fixed-budget gain stays positive in all 20 settings at every fraction. At 25\%, clustered labels come from 2--5 cells instead of 17--20 and retain 53--88\% of each benchmark's average random-sampling gain (Table~\ref{tab:clustered}), so target labels keep at least half of their value under concentrated collection.

\begin{table}[b]
  \caption{Fixed-budget gain at a 25\% target share, with target labels drawn by spatial cluster or at random.}
  \label{tab:clustered}
  \centering
  \small
  \setlength{\tabcolsep}{4pt}
  \begin{tabular}{@{}lccc@{}}
    \toprule
    & Cells drawn & \multicolumn{2}{c}{25\% gain} \\
    \cmidrule(l){3-4}
    Benchmark & clustered / random & clustered & random \\
    \midrule
    CropHarvest & 2.4 / 17.4 & .066 & .125 \\
    EuroCropsML & 3.7 / 20.0 & .053 & .069 \\
    BreizhCrops & 4.6 / 20.0 & .033 & .045 \\
    PASTIS-R & 5.2 / 19.8 & .063 & .072 \\
    \bottomrule
  \end{tabular}
\end{table}

Across the 20 evaluated settings, the headline ID--OOD gap is positively associated with the gain from allocating 25\% of the fixed label budget to the target region (Pearson $r=.637$; Spearman $\rho=.713$), so failure severity is directionally informative. However, the pooled linear fit accounts for only 41\% of cross-setting variation. Galileo's nearly equal gaps on CropHarvest and PASTIS-R (.125 versus .136) correspond to gains of .148 and .060, respectively, a more than twofold difference. The association stays positive for learned EOFMs alone ($r=.625$) and after subtracting benchmark means ($r=.657$). The gap alone is therefore insufficient: deployment decisions also require a direct label-access comparison and the resulting absolute target performance.

Adding 50 target labels to the complete source pool instead raises scores by only .0004--.042, depending on the benchmark, because it adds to rather than reallocates a much larger training set.

\researchanswer{2}{Target-region labels improve every setting and are worth more than the same number of source labels. Target-only training gains 3.0--24.8 points, replacing 25\% of a fixed budget gains 1.6--14.8 points, and some settings still have low absolute performance despite target-region labels.}

\subsection{RQ3: How Does Split Construction Change Conclusions About Geographic Robustness?}

\paragraph{Motivation.}
Prior suites each fix one or two split constructions (Table~\ref{tab:novelty}). If the EOFM ranking depends on that choice, a benchmark whose split does not match the deployment can point a practitioner to the wrong model. To test this, we compare the same EOFMs under four split constructions.

\paragraph{Experiment.}
Using the four constructions defined in Section~\ref{sec:split-constructions}, we compare source-only performance while holding the EOFM, probe design, metric, and probe-selection procedure fixed, and record which representation scores highest.

\paragraph{Results.}

Even among the three held-out constructions, the definition of the held-out population moves scores substantially. On the same EOFM and task, dataset-defined and geographic scores differ by up to .201 (Presto on PASTIS-R: .330 versus .129), and the named geographic holdout and spatial clustering differ by up to .098 for a learned EOFM (Presto on CropHarvest: .708 versus .806).

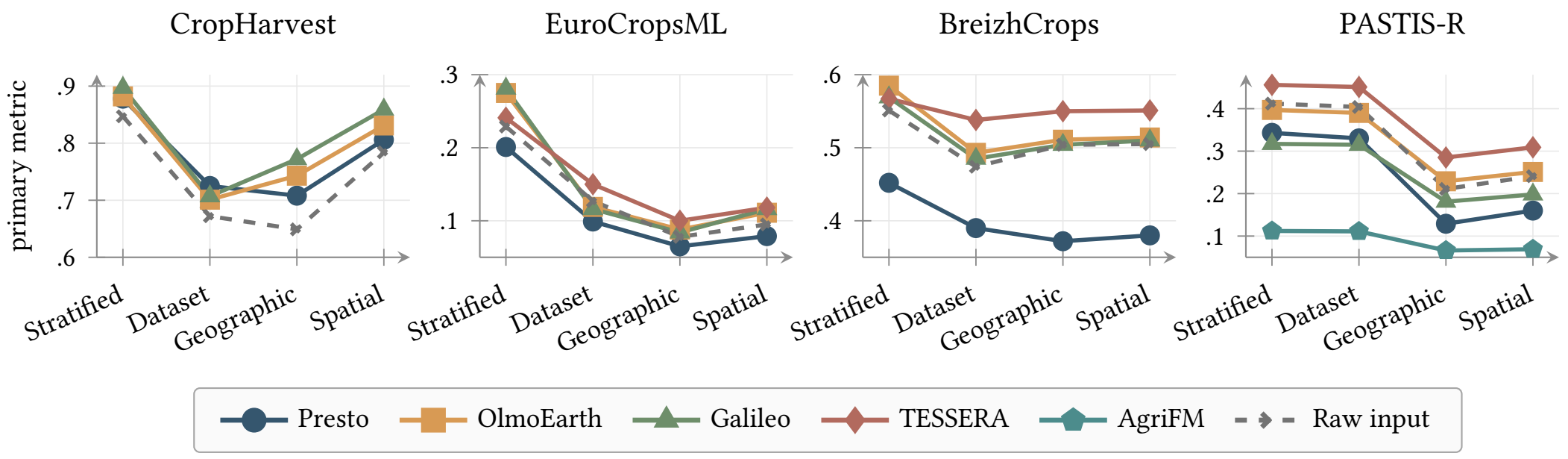
\begin{figure*}[t]
  \centering
  \begin{tikzpicture}
    \begin{groupplot}[
      group style={group size=4 by 1, horizontal sep=0.62cm},
      width=.245\textwidth,
      height=3.2cm,
      axis lines=left,
      xmin=0.7,
      xmax=4.3,
      xtick={1,2,3,4},
      xticklabels={Stratified,Dataset,Geographic,Spatial},
      x tick label style={font=\footnotesize, rotate=24, anchor=north east},
      tick label style={font=\footnotesize},
      tick style={draw=black!45, line width=0.35pt},
      axis line style={draw=black!45, line width=0.4pt},
      grid=major,
      grid style={draw=black!9, line width=0.3pt},
      title style={font=\small, text height=1.5ex, text depth=.3ex},
      label style={font=\footnotesize},
      every axis plot/.append style={line width=1.05pt, mark size=2.0pt},
      legend style={
        font=\footnotesize,
        draw=black!35,
        fill=black!2,
        rounded corners=1.5pt,
        inner xsep=6pt,
        inner ysep=3pt,
        legend columns=6,
        /tikz/every even column/.append style={column sep=5pt}
      },
      legend image post style={line width=1.25pt, mark size=2.5pt},
      legend cell align=left
    ]
      \nextgroupplot[
        title={CropHarvest},
        ylabel={primary metric},
        ymin=.60,
        ymax=.92,
        ytick={.6,.7,.8,.9},
        yticklabels={.6,.7,.8,.9}
      ]
        \addplot[cSlate,mark=*] coordinates {(1,.878)(2,.725)(3,.708)(4,.806)};
        \addplot[cOrange,mark=square*] coordinates {(1,.882)(2,.701)(3,.743)(4,.831)};
        \addplot[cSage,mark=triangle*] coordinates {(1,.897)(2,.707)(3,.772)(4,.859)};
        \addplot[black!55,dashed,mark=x] coordinates {(1,.847)(2,.672)(3,.649)(4,.784)};

      \nextgroupplot[
        title={EuroCropsML},
        ymin=.05,
        ymax=.30,
        ytick={.1,.2,.3},
        yticklabels={.1,.2,.3}
      ]
        \addplot[cSlate,mark=*] coordinates {(1,.201)(2,.099)(3,.065)(4,.079)};
        \addplot[cOrange,mark=square*] coordinates {(1,.275)(2,.119)(3,.088)(4,.111)};
        \addplot[cSage,mark=triangle*] coordinates {(1,.281)(2,.116)(3,.084)(4,.116)};
        \addplot[cRust,mark=diamond*] coordinates {(1,.241)(2,.150)(3,.100)(4,.118)};
        \addplot[black!55,dashed,mark=x] coordinates {(1,.229)(2,.127)(3,.078)(4,.095)};

      \nextgroupplot[
        title={BreizhCrops},
        ymin=.35,
        ymax=.60,
        ytick={.4,.5,.6},
        yticklabels={.4,.5,.6}
      ]
        \addplot[cSlate,mark=*] coordinates {(1,.452)(2,.390)(3,.372)(4,.380)};
        \addplot[cOrange,mark=square*] coordinates {(1,.585)(2,.493)(3,.511)(4,.514)};
        \addplot[cSage,mark=triangle*] coordinates {(1,.569)(2,.485)(3,.504)(4,.510)};
        \addplot[cRust,mark=diamond*] coordinates {(1,.567)(2,.538)(3,.550)(4,.551)};
        \addplot[black!55,dashed,mark=x] coordinates {(1,.551)(2,.474)(3,.504)(4,.505)};

      \nextgroupplot[
        title={PASTIS-R},
        ymin=.05,
        ymax=.48,
        ytick={.1,.2,.3,.4},
        yticklabels={.1,.2,.3,.4},
        legend to name=splitranklegend
      ]
        \addplot[cSlate,mark=*] coordinates {(1,.343)(2,.330)(3,.129)(4,.160)};
        \addlegendentry{Presto}
        \addplot[cOrange,mark=square*] coordinates {(1,.397)(2,.390)(3,.229)(4,.251)};
        \addlegendentry{OlmoEarth}
        \addplot[cSage,mark=triangle*] coordinates {(1,.317)(2,.315)(3,.181)(4,.198)};
        \addlegendentry{Galileo}
        \addplot[cRust,mark=diamond*] coordinates {(1,.456)(2,.451)(3,.285)(4,.309)};
        \addlegendentry{TESSERA}
        \addplot[cTeal,mark=pentagon*] coordinates {(1,.112)(2,.111)(3,.066)(4,.069)};
        \addlegendentry{AgriFM}
        \addplot[black!55,dashed,mark=x] coordinates {(1,.412)(2,.404)(3,.211)(4,.241)};
        \addlegendentry{Raw input}
    \end{groupplot}
    \node[anchor=north] at ($(group c2r1.south)!0.5!(group c3r1.south)+(0,-1.04cm)$)
      {\ref{splitranklegend}};
  \end{tikzpicture}
  \Description{Four line panels, one per primary benchmark, plotting each representation's score under the stratified random, dataset-defined, geographic holdout, and spatial clustering splits. Scores fall from the stratified split to the held-out constructions, and the highest-scoring representation changes on CropHarvest, EuroCropsML, and BreizhCrops.}
  \caption{Primary-metric means across split constructions; panels use separate vertical ranges.}
  \label{fig:split-ranks}
\end{figure*}

The highest-scoring representation changes in three of four benchmarks. CropHarvest switches between Galileo under three constructions and Presto under the dataset-defined split; EuroCropsML switches between Galileo under the stratified split and TESSERA under every held-out construction, and BreizhCrops between OlmoEarth and TESSERA in the same way; PASTIS-R retains TESSERA throughout. Figure~\ref{fig:split-ranks} plots every score, including the raw-input control, and Appendix Table~\ref{tab:regimes-full} lists them.

Split constructions do not impose a consistent ordering from easier to harder. Spatial clustering is less severe than the named geographic holdout on CropHarvest, EuroCropsML, and PASTIS-R, but remains close to the geographic result on BreizhCrops. The dataset-defined split is sometimes easier and sometimes harder than spatial clustering. Consequently, a benchmark name and nominal ``OOD'' designation are insufficient to reproduce either the score or the representation ordering.

\researchanswer{3}{Split construction can change which EOFM scores highest, as it does in three of four benchmarks, and moves scores by up to 20.1 points among held-out constructions alone. Geographic OOD evaluation therefore requires a deployment-aligned regional holdout.}

\subsection{RQ4: Are Frozen EOFM Representations Better Than Raw Inputs?}

\paragraph{Motivation.}
EOFMs are adopted on the assumption that their representations improve on the satellite inputs they encode, yet lightweight baselines have been competitive in prior work \citep{mosaiks,cropnet,chang,pangaea}. We test this assumption under geographic shift with an identical probe.

\paragraph{Experiment.}
The raw-input control applies the same geographic split, selected examples, label access, probe, and target test set to the native inputs. It concatenates 12 calendar-month mean composites of every native band and flattens them, setting unobserved months to zero and leaving standardization to the probe. Its width is 216 on CropHarvest (11 Sentinel-2 bands and NDVI, VV and VH, temperature, precipitation, elevation, and slope), 168 on EuroCropsML and BreizhCrops (13 Sentinel-2 bands and NDVI), 180 on SustainBench-Kenya (the same 14 channels and GCVI), and 168 per pixel on PASTIS-R (10 Sentinel-2 bands and NDVI, three Sentinel-1 channels), between the 128-d and the 768--1024-d EOFMs. This tests whether the learned representation improves over raw inputs under the same probe procedure; it does not isolate architecture from pretraining, preprocessing, or spatial context.

\paragraph{Results.}

Across the 16 learned-representation comparisons supported by the geographic raw-input control, 11 point estimates exceed raw input and five do not. Within-region paired tests place ten above raw, five below, and one indistinguishable from it (Galileo on BreizhCrops, $+.0001$). The best learned representation exceeds raw on every benchmark.

Feature width does not order these comparisons. Two of the five representations below raw are 768- and 1024-d (Galileo and AgriFM on PASTIS-R), whereas 128-d TESSERA exceeds raw on all three benchmarks where it is evaluated. Reducing every representation, including raw, to 128 dimensions by PCA fit on each probe's training rows leaves 10 of 16 learned representations above raw and the highest-scoring one above raw on every benchmark, by .025--.117, while raw itself moves by at most .016.

\researchanswer{4}{EOFM representations are not consistently better than raw inputs. Under the same probe, five of 16 learned representations score below raw inputs, although the highest-scoring representation exceeds raw input on each benchmark.}

\subsection{Robustness Checks}
\label{sec:checks}

\paragraph{Regularization.} To check that the fixed $\lambda$ is fair to every representation, we also fit each of the 7,528 headline probes behind RQ1--RQ4 (20 settings, eight seeds) with $C = 1/\lambda$ selected from $\{0.01, 0.1, 1, 10, 100\}$ on validation data drawn from each probe's own training population, never on target-test examples. Tuning changes scores by $+.0003$ on average, with a median absolute change of .006. Every ID--OOD gap, target-only gain, and fixed-budget gain stays positive in all 20 settings, and the same five learned representations fall below raw.

The RQ3 leaders are the least stable part. Under tuning, TESSERA leads BreizhCrops under every construction, so the top representation changes in two of four benchmarks rather than three.

\paragraph{Calibration, inputs, and probes.} Top-label ECE increases from the stratified random split to the geographic holdout in all 20 settings; on CropHarvest, ECE, Brier score, and NLL increase for every representation. EuroCropsML's unsupported target-class prevalence averages 7.3\%, but restricting the label-access comparison to shared classes changes its gain by at most .002, while worst-region shared-class macro-F1 remains between .003 and .018.

Restricting every representation to Sentinel-2 and time changes geographic-holdout scores by at most .024 on CropHarvest and .020 on PASTIS-R. The highest-scoring PASTIS-R representation is unchanged, CropHarvest's top two representations become nearly tied, and the raw-input and split-sensitivity conclusions hold.

Under identical examples and weights, the 50\% fixed-budget gain remains positive in all 14 tabular settings under both the logistic probe and a shallow MLP (hidden layers of 256 and 128 units, trained on $\min(B_d, 100\mathrm{k})$ units). Their gains have Pearson correlation .912 and Spearman correlation .758, while MLP-minus-logistic differences range from $-.015$ to .072. On EuroCropsML, repeating both allocation endpoints at 25k, 50k, and 100k training caps preserves a positive gain throughout and changes any gain by at most .016.

\subsection{Replication on a Fifth Benchmark}
\label{sec:kenya}

SustainBench-Kenya \citep{sustainbench} labels 5,685 smallholder fields in three Kenyan counties with nine crop-type classes from Sentinel-2 time series. We apply the protocol unchanged with each county as a target ($B_d = 1{,}309$ fields), evaluating Presto, OlmoEarth, Galileo, TESSERA, and the raw-input control. The release has no field coordinates, so it uses no distance purge and no spatial clustering split.

The headline findings replicate in Table~\ref{tab:decomp}, with ID--OOD gaps of .183--.352 on the target-test portion, complete-pool target-only gains of .121--.263, and a 25\% fixed-budget gain of .071--.177, each positive in the within-region test for every county. Worst-county source-only macro-F1 is .100--.219. Here all four EOFMs exceed raw under the geographic holdout (.195--.237 versus .118, significant in every county), while with complete-pool target labels raw reaches .381, above Presto, Galileo, and TESSERA. The advantage of the EOFMs on SustainBench-Kenya therefore comes from transfer to an unlabeled county rather than from a better fit to local labels.
\FloatBarrier

\section{Discussion and Reporting Recommendations}
The results imply five reporting recommendations:
\begin{itemize}
    \item \textbf{Use a deployment-aligned geographic split.} RQ1 finds an ID--OOD gap in every setting, while RQ3 shows that split construction changes its magnitude and the highest-scoring representation. Use a region-disjoint holdout aligned with deployment and name the target population; label stratified random, dataset-defined, and spatial-clustering splits as references or sensitivity analyses.
    \item \textbf{Separate transfer severity from mitigation.} RQ2 shows that target-region labels improve every setting, but by varying amounts and sometimes to a still-low score. Pair the source-only target score with a target-only reference and a fixed-budget allocation curve, and report additive gains separately.
    \item \textbf{Report regional failures and a raw-input control.} RQ1 shows that benchmark means can conceal near-zero regional performance, while RQ4 shows that learned representations do not consistently outperform raw inputs. Report every target region, the worst-region score, within-region tests separately from across-region spread, and an identical-learner raw-input control.
    \item \textbf{Report calibration and unsupported classes separately.} Calibration worsens under geographic holdout in all 20 settings, while some target classes are absent from probe training. Reports should therefore include top-label ECE on all target examples, shared-class NLL and Brier score, and unsupported target-class prevalence.
    \item \textbf{Document input and probe sensitivity.} Common-input restrictions narrow some EOFM differences, while the allocation result remains positive across probe families and training caps. Reports should state each EOFM's input contract, describe native-input scores as representation-system comparisons, and test headline conclusions under common inputs and an alternative probe.
\end{itemize}

\paragraph{Scope.} ARVA evaluates frozen representations because embedding products and cached features are a main route by which EOFMs reach agricultural deployment, and because fine-tuning does not reliably add geographic robustness. EarthShift reports that robustness does not improve, and sometimes worsens, when encoders are fine-tuned; MMEarth-Bench finds a smaller random-versus-Africa gap under linear probing than under fine-tuning; and across ten distribution shifts, fine-tuning gained about 2\% in distribution but lost about 7\% out of distribution relative to linear probing \citep{earthshift,mmearthbench,kumar}. A frozen representation is also what lets the fixed-budget comparison attribute a change in target performance to label origin, since under fine-tuning each training set would produce its own representation. The protocol still applies to adapted models, where it compares complete adapted systems.

Conclusions are scoped to the agricultural tasks and frozen representations evaluated. Three primary benchmarks have three or four target regions, so their across-region summaries describe those regions rather than a wider population, and budgets are counted in each benchmark's own unit without a cost model, which a deployer can supply by rerunning the harness with their own unit, budget, and target fractions.

\section{Conclusion and Future Work}
A single ID--OOD gap does not tell a deployer whether a frozen EOFM will work in a new agricultural region, or how to recover when it does not. ARVA shows that labels from the new region are an effective way to recover. They are worth more than the same number of labels from other regions, and replacing a quarter of a fixed label budget with them improves every setting on all five benchmarks, by 1.6--17.7 points. The ID--OOD gap is only a partial guide to this benefit, so the value of local labels has to be measured directly. Conclusions about robustness also depend on how the held-out region is defined, since the definition alone moves scores by up to 20.1 points and can change which EOFM scores highest. A benchmark mean can hide a region where the probe fails, as on EuroCropsML, where the worst country averages a macro-F1 of .010. Learned representations also do not consistently outperform the raw inputs they encode. An evaluation that supports deployment therefore needs a deployment-aligned split, scores for every target region, a target-label comparison, and a raw-input control.

Future work can broaden the present evaluation of five frozen EOFMs and five agricultural benchmarks to additional regions, tasks, shift types, and adaptation regimes. Controlled studies can further isolate the effects of preprocessing, spatial context, pretraining, and architecture beyond the current common-input ablations. Deployment-specific extensions can also go beyond the clustered acquisition tested here to feasible collection strategies and locally appropriate cost models.

\begin{acks}
This research was supported by Purdue University's Summer Undergraduate Research Fellowship (SURF), NSF (IIS-2212097), and ARL (W911NF-20-2-0221).
\end{acks}

\bibliographystyle{ACM-Reference-Format}
\bibliography{references}

\appendix
\raggedbottom

\section{Datasheet: Holdouts, Purges, and Inputs}
\label{sec:datasheet}
Geographic and spatial-clustering holdouts exclude source examples within 50, 25, 5, and 2\,km of the CropHarvest, EuroCropsML, BreizhCrops, and PASTIS-R targets, respectively. Table~\ref{tab:geographic-counts} gives the realized partition sizes.

\textbf{CropHarvest} is a global binary crop/non-crop task over sample time series. The source-only geographic analysis has 11 geographic targets (Ethiopia, Ile-de-France, Kenya, LEM Brazil, Mali, Martinique, R\'eunion, Rwanda, Sudan, Togo, and Kern County, USA) plus four additional stress-test targets in Central Asia, Tanzania, Uganda, and Zimbabwe. Kern County fails the fixed-budget allocation audit, so ten targets enter the allocation aggregate. The dataset-defined split holds out Kenya, Brazil, and Togo. Native inputs include Sentinel-1, Sentinel-2, ERA5, SRTM, and NDVI at monthly cadence.

\textbf{EuroCropsML} comprises parcels from Estonia, Latvia, and Portugal for multiclass crop-type prediction. We use leave-one-country-out with a 25\,km purge, the Sentinel-2-only product, and HCAT labels truncated to 6 digits.

\textbf{BreizhCrops} is a multiclass crop-type task over Sentinel-2 L1C parcel time series in Brittany. We hold out folds frh01--04 with a 5\,km purge; the dataset-defined split uses frh04 for testing and frh03 for validation. Parcel coordinates come from the dataset shapefile.

\textbf{PASTIS-R} is a French crop-type segmentation task over $64\times64$ Sentinel-1/2 patches. The geographic construction holds out each target tile group in turn; budgets and resampling operate on patches rather than pixels. A degenerate class is removed, and a single Sentinel-1 orbit is used.

\textbf{SustainBench-Kenya} labels fields in Bungoma, Busia, and Siaya counties in 2017 with nine classes: banana, beans, cassava, groundnut, maize, non-crop, other, sugarcane, and sweet potatoes. Each field is a daily Sentinel-2 series of 13 bands and GCVI with cloudy days masked, to which we add NDVI; the release's 53 pilot and 8 unlabeled records are excluded. Without field coordinates, county holdouts use no purge, and the dataset-defined split uses the released county test folds.

\begin{table*}[t]
\caption{Realized partition sizes. Stratified train uses the stratified random split; other columns range over geographic holdouts.}
\label{tab:geographic-counts}
\centering\footnotesize
\setlength{\tabcolsep}{4pt}
\begin{tabular}{@{}lrrrrrrr@{}}
\toprule
Benchmark & Stratified train & Source train & Source validation & Source test & Target labels & Target test & Total \\
\midrule
CropHarvest & 54.2k & 45.2--53.9k & 5.65--6.74k & 5.65--6.74k & 0.23--8.94k & 0.058--2.24k & 67.7k \\
EuroCropsML & 565.3k & 200.5--485.6k & 25.1--60.7k & 25.1--60.7k & 79.7--344.9k & 19.9--86.2k & 706.7k \\
BreizhCrops & 486.6k & 319.0--365.2k & 39.9--45.6k & 39.9--45.6k & 98.1--142.9k & 24.5--35.7k & 608.3k \\
PASTIS-R (patches) & 1,945 & 1,368--1,520 & 171--191 & 171--191 & 424--578 & 107--145 & 2,433 \\
SustainBench-Kenya & 4,547 & 2,871--3,238 & 360--405 & 360--405 & 1,309--1,675 & 328--419 & 5,685 \\
\bottomrule
\end{tabular}
\end{table*}

\section{EOFM Coverage and Input Pathways}
\label{sec:compat}
TESSERA encodes individual acquisitions with RTC Sentinel-1, whereas CropHarvest provides only monthly composites with GRD Sentinel-1, and AgriFM has no pathway for the point and parcel datasets, so these pairings are excluded. Presto encodes point time series, and on PASTIS-R each pixel's series, reassembled into a dense map. OlmoEarth treats point and parcel examples as $1\times1$ spatial inputs, following its published CropHarvest and BreizhCrops evaluations, and PASTIS-R as native patches. TESSERA uses only its Sentinel-2 branch where Sentinel-1 is unavailable. Galileo uses its point pathway for classification and its spatial pathway for PASTIS-R. Missing optional modalities use each EOFM's native missing-input mechanism rather than imputation. On PASTIS-R, a per-pixel linear probe is fit to the dense embedding map and scored with mIoU.

\section{Allocation Eligibility and Budgets}
\label{sec:allocation-eligibility}
Eligibility is determined before results are inspected. A target region must provide valid source-training, target-training, and target-test populations, with at least 50 labeled units in both training pools; binary pools must contain both classes, and multiclass and segmentation pools at least two non-void classes. Unsupported target classes are retained and reported through their count and prevalence. For each target and seed, predeclared label-blind source and target orders are audited at every fraction $f$. If any route is infeasible, the whole target region moves to the stress set for every representation and seed, $B_d$ is recomputed, and the audit repeats until the eligible set is stable. A benchmark enters the fixed-budget aggregate only if $B_d$ is at least 50 units and at least three targets remain. Selections are nested: a route uses the first $B_d-k_f$ units of the frozen source order and the first $k_f$ units of the frozen target order. Any later pixel sampling on PASTIS-R is deterministic and does not redefine the budget. The resulting budgets are 232 samples over 10 CropHarvest targets; 79,704 parcels over 3 EuroCropsML countries; 98,091 parcels over 4 BreizhCrops folds; 424 patches over 4 PASTIS-R tile groups; and 1,309 fields over 3 SustainBench-Kenya counties.

\section{Shifts Inherent to Geographic Holdouts}
\label{sec:confounds-supp}
\textbf{Label support.} EuroCropsML's leave-one-country-out split places some crop classes only in the held-out country. Unsupported prevalence averages 7.3\% across targets: Portugal contributes 22.0\%, Latvia 0.04\%, and Estonia none, and the source population lacks six target classes for Portugal and two for Latvia. Restricting scoring to examples whose true class the source-only probe supports changes the target-label gain by at most .002, while worst-region shared-class macro-F1 remains between .003 and .018. BreizhCrops contains no unsupported target classes.
\textbf{Climate and time.} A country holdout is also a climate holdout (Portugal is K\"oppen class C; Estonia and Latvia are class D). On CropHarvest, region and observation year are strongly entangled (NMI $=0.70$; the year is $92\%$ determined by the region), whereas the other primary benchmarks each use a single reference period. We treat both couplings as part of the deployment condition: a new region brings its own climate and, on CropHarvest, its own observation years.

\begin{table*}[t]
  \caption{Primary metric across split constructions. Bold marks the highest-scoring learned representation.}
  \label{tab:regimes-full}
  \centering
  \footnotesize
  \setlength{\tabcolsep}{5pt}
  \begin{tabular}{@{}llrrrr@{\qquad}llrrrr@{}}
    \toprule
    Benchmark & Representation & \shortstack{Stratified\\random} & \shortstack{Dataset-\\defined} & \shortstack{Geographic\\holdout} & \shortstack{Spatial\\clustering} & Benchmark & Representation & \shortstack{Stratified\\random} & \shortstack{Dataset-\\defined} & \shortstack{Geographic\\holdout} & \shortstack{Spatial\\clustering} \\
    \midrule
    CropHarvest & Presto & .878 & \textbf{.725} & .708 & .806 & BreizhCrops & Presto & .452 & .390 & .372 & .380 \\
      & OlmoEarth & .882 & .701 & .743 & .831 & & OlmoEarth & \textbf{.585} & .493 & .511 & .514 \\
      & Galileo & \textbf{.897} & .707 & \textbf{.772} & \textbf{.859} & & Galileo & .569 & .485 & .504 & .510 \\
      & Raw & .847 & .672 & .649 & .784 & & TESSERA & .567 & \textbf{.538} & \textbf{.550} & \textbf{.551} \\
      & & & & & & & Raw & .551 & .474 & .504 & .505 \\
    \cmidrule(r){1-6}\cmidrule(l){7-12}
    EuroCropsML & Presto & .201 & .099 & .065 & .079 & PASTIS-R & Presto & .343 & .330 & .129 & .160 \\
      & OlmoEarth & .275 & .119 & .088 & .111 & & OlmoEarth & .397 & .390 & .229 & .251 \\
      & Galileo & \textbf{.281} & .116 & .084 & .116 & & Galileo & .317 & .315 & .181 & .198 \\
      & TESSERA & .241 & \textbf{.150} & \textbf{.100} & \textbf{.118} & & TESSERA & \textbf{.456} & \textbf{.451} & \textbf{.285} & \textbf{.309} \\
      & Raw & .229 & .127 & .078 & .095 & & AgriFM & .112 & .111 & .066 & .069 \\
      & & & & & & & Raw & .412 & .404 & .211 & .241 \\
    \bottomrule
  \end{tabular}
\end{table*}

\begin{table*}[t]
\caption{Regional detail for the ID--OOD gap and the 25\% fixed-budget gain. Worst is the lowest source-only target-test score among regions. This gap scores the source-only probe on the whole target region rather than the 20\% test portion of Table~\ref{tab:decomp}; the two differ by at most .005 on the primary benchmarks and .012 on SustainBench-Kenya, with the same signs and ordering. Across regions: a 95\% bootstrap over CropHarvest's target regions, elsewhere the minimum / median / maximum of the region means. Within region: a 95\% paired $t$ interval over the eight seeds in each region, with equal region weight.}
\label{tab:ci}
\centering\footnotesize
\setlength{\tabcolsep}{4pt}
\begin{tabular}{@{}llrrccrcc@{}}
\toprule
 & & & \multicolumn{3}{c}{ID$-$OOD gap, whole target region} & \multicolumn{3}{c}{25\% fixed-budget gain} \\
\cmidrule(lr){4-6}\cmidrule(l){7-9}
Benchmark & Representation & Worst & Gap & Across regions & Within region & Gain & Across regions & Within region \\
\midrule
CropHarvest & Presto & .333 & .172 & [.062, .297] & [.167, .177] & .144 & [.093, .199] & [.100, .189] \\
 & OlmoEarth & .318 & .141 & [.031, .271] & [.139, .143] & .123 & [.079, .164] & [.095, .151] \\
 & Galileo & .355 & .124 & [.021, .244] & [.120, .128] & .148 & [.087, .213] & [.121, .175] \\
 & Raw & .202 & .198 & [.057, .341] & [.193, .203] & .086 & [.056, .117] & [.051, .121] \\
\midrule
EuroCropsML & Presto & .012 & .137 & .106 / .116 / .189 & [.136, .138] & .061 & .030 / .031 / .122 & [.058, .064] \\
 & OlmoEarth & .014 & .190 & .154 / .155 / .261 & [.186, .193] & .076 & .027 / .047 / .154 & [.072, .080] \\
 & Galileo & .002 & .200 & .153 / .169 / .279 & [.197, .203] & .089 & .043 / .052 / .174 & [.086, .092] \\
 & TESSERA & .013 & .145 & .103 / .105 / .228 & [.143, .147] & .061 & .023 / .036 / .124 & [.057, .065] \\
 & Raw & .009 & .153 & .114 / .127 / .219 & [.152, .154] & .058 & .024 / .035 / .116 & [.056, .061] \\
\midrule
BreizhCrops & Presto & .307 & .080 & .014 / .081 / .145 & [.078, .082] & .071 & .021 / .067 / .131 & [.069, .074] \\
 & OlmoEarth & .488 & .074 & .051 / .074 / .097 & [.064, .084] & .047 & .031 / .048 / .062 & [.039, .055] \\
 & Galileo & .483 & .065 & .042 / .066 / .084 & [.056, .073] & .050 & .034 / .053 / .062 & [.042, .059] \\
 & TESSERA & .540 & .017 & .008 / .017 / .026 & [.015, .019] & .016 & .009 / .016 / .021 & [.011, .020] \\
 & Raw & .481 & .048 & .018 / .051 / .071 & [.046, .050] & .043 & .020 / .042 / .068 & [.040, .046] \\
\midrule
PASTIS-R & Presto & .052 & .216 & .123 / .226 / .290 & [.211, .221] & .102 & .057 / .097 / .158 & [.094, .111] \\
 & OlmoEarth & .117 & .171 & .113 / .145 / .280 & [.165, .176] & .075 & .056 / .079 / .087 & [.070, .080] \\
 & Galileo & .102 & .138 & .096 / .119 / .216 & [.133, .142] & .060 & .040 / .064 / .072 & [.057, .063] \\
 & TESSERA & .121 & .175 & .080 / .142 / .335 & [.170, .180] & .074 & .043 / .080 / .093 & [.069, .080] \\
 & AgriFM & .048 & .048 & .036 / .045 / .065 & [.046, .050] & .018 & .013 / .018 / .023 & [.016, .020] \\
 & Raw & .092 & .206 & .113 / .194 / .324 & [.202, .211] & .100 & .072 / .092 / .144 & [.093, .107] \\
\midrule
SustainBench- & Presto & .159 & .184 & .128 / .206 / .220 & [.178, .190] & .071 & .069 / .069 / .074 & [.055, .086] \\
Kenya & OlmoEarth & .208 & .255 & .244 / .257 / .265 & [.246, .264] & .104 & .065 / .099 / .148 & [.093, .114] \\
 & Galileo & .180 & .238 & .210 / .240 / .265 & [.231, .246] & .089 & .055 / .072 / .141 & [.079, .099] \\
 & TESSERA & .219 & .201 & .177 / .212 / .213 & [.193, .208] & .095 & .053 / .115 / .116 & [.082, .107] \\
 & Raw & .100 & .351 & .331 / .353 / .368 & [.341, .361] & .177 & .129 / .166 / .236 & [.165, .190] \\
\bottomrule
\end{tabular}
\end{table*}

\section{Compute and Reproducibility}
\label{sec:compute}
Encoding dominates compute. Embedding one sample costs $4.2\times10^{5}$ multiply--accumulates (MACs) for Presto, $5.4\times10^{8}$ for TESSERA, $9.5\times10^{8}$ for AgriFM, $1.06\times10^{9}$ for OlmoEarth, and $1.45\times10^{9}$ for Galileo, while the raw-input control needs no encoding and a linear probe adds at most $3.1\times10^{4}$ MACs per sample. Each sample is therefore encoded once and reused across split constructions and label budgets. Manifests bind each cached embedding to its dataset, checkpoint, sample order, code, environment, splits, seeds, and probe settings, so mismatched artifacts cannot be pooled. Encoding ran on single-GPU workstations and probing on a CPU cluster, with PyTorch under Python~3.11.
 
\end{document}